\documentclass[letterpaper]{article}
\usepackage[preprint]{aaai2027}
\usepackage[hyphens]{url}
\usepackage{amsmath,amssymb,amsfonts}
\usepackage{graphicx}
\usepackage{natbib}
\usepackage{caption}
\usepackage{textcomp}
\usepackage{xcolor}
\usepackage{booktabs}
\usepackage{multirow}
\usepackage{algorithm}
\usepackage{algpseudocode}
\usepackage{tabularx}
\begin{document}

\title{Topology-Guided Soft Assignment to Perturbed ETF Reference Vectors for Multi-View Clustering}

\author{
    Yu Ouyang\equalcontrib,
    Jingxuan Li\equalcontrib,
    Guoqing Chao\corresponding
}
\affiliations{
    Harbin Institute of Technology,\\
    2 West Culture Road, Weihai, Shandong 264209, China\\
    guoqingchao10@gmail.com
}

\maketitle

\begin{abstract}
Recent studies have introduced equiangular tight frame (ETF) geometry into multi-view representation 
learning to enhance the separability among different clusters. However, without label supervision, 
the correspondence between samples and ETF directions cannot be obtained directly, limiting the direct 
application of ETF geometry to multi-view clustering. To address this issue, we propose Topology-Guided Soft 
Assignment for Multi-View Clustering (TSA-MVC). First, the topology-guided soft assignment component combines 
individual and neighborhood assignment distributions and exploits local structural consistency to estimate more 
reliable soft assignments of samples to perturbed ETF reference vectors. Second, the guarded collaborative collapse 
component employs capacity reweighting to limit the concentration of samples on a small subset of reference 
vectors, while reliability weighting and a warm-up stage reduce the interference of uncertain assignments 
with representation learning. Experiments on six multi-view benchmark datasets show that TSA-MVC improves ACC, 
NMI, and ARI by an average of 1.55\%, 2.64\%, and 2.36\% over state-of-the-art baseline methods.
Ablation studies also show that each component is effective.
\end{abstract}

\begin{links}
    \link{Code}{https://github.com/night-oy/TSA-MVC}
\end{links}

\section{Introduction}
Recently, Equiangular Tight Frame (ETF) geometry has been introduced
into multi-view representation learning~\cite{chao2026trashtotreasure,chao2025incomplete}
to improve class geometry.
An ETF consists of vectors with equal norms and pairwise inner products of equal magnitude. This regular structure provides different geometric
references for different classes~\cite{papyan2020neuralcollapse,mixon2020ufm,kothapalli2022ncreview}. By imposing a predefined geometric structure on latent cluster centers, ETF-based methods explicitly regularize the relative arrangement of cluster centers instead of allowing it to emerge entirely from training. Following this idea, NCPD-TSMVC~\cite{guo2026ncpdtsmvc} extracts neural collapse prototype priors from a classifier pretrained on labeled data to guide semi-supervised multi-view representation learning. In the unsupervised setting, MAGIC~\cite{zhang2025magic}
constructs Max-Mahalanobis anchors whose geometry
is equivalent to that of an ETF
and learns a cross-view consensus representation with view-specific
projection matrices via coordinate descent. These studies indicate that uniformly separated geometric references can improve intra-class compactness and inter-class separability.

However, applying ETF geometry to unsupervised deep multi-view clustering~\cite{liudual,yu2025incomplete} remains challenging. 
First, unlike supervised settings, where labels directly
determine the correspondence between samples and ETF vectors, the
appropriate ETF direction for each unlabeled sample is unknown. More
critically, correspondences inferred from evolving representations are
inherently uncertain. Once used to guide representation learning,
incorrect correspondences may be  reinforced during
optimization.

To address these challenges, we propose Topology-Guided Soft Assignment for Multi-View Clustering (TSA-MVC). TSA-MVC uses perturbed ETF reference vectors as candidate cluster directions and employs view-specific encoders to learn nonlinear representations. 
The
view-specific representations are fused according to their maximum
inner product scores with the shared reference vectors, and the fused representation is then used to compute an individual assignment distribution for each sample.
TSA-MVC then combines the individual assignment distribution with the distribution aggregated from neighboring samples to construct a topology-guided soft assignment, thus improving the reliability of the estimated correspondence between samples and ETF directions. The resulting assignments are used to construct targets for collaborative collapse, which guides the fused representations toward
the reference directions indicated by these targets. Since assignment targets derived from early representations would be
unreliable, TSA-MVC introduces a safeguard module comprising warm-up, capacity reweighting, and reliability weighting. 
In addition, the collaborative collapse loss and the safeguard
module constitute Guarded Collaborative Collapse. 
The topology graph is also refined using current representations and prediction distributions. After training, each sample is assigned to
the reference vector having the largest inner product with its fused representation.

The main contributions are summarized as follows: 

\begin{itemize}

\item We proposed TSA-MVC, which introduces perturbed ETF reference vectors as shared geometric references for deep multi-view clustering and explicitly constrains the directional arrangement of latent clusters.

\item We developed topology-guided soft assignment and guarded collaborative collapse to establish reliable correspondences between unlabeled samples and ETF directions. The former combines individual and neighborhood assignment distributions, while the latter limits the influence of
uncertain assignments on representation learning.

\item We evaluated TSA-MVC on six benchmark datasets and performed extensive ablation studies to demonstrate the effectiveness and superiority of the proposed method.

\end{itemize}

\section{Related Works}

\subsection{Deep Multi-View Clustering}

In recent years, DMVC has developed rapidly~\cite{chao2024incomplete} due to the strong feature extraction ability of deep neural networks. According to the clustering mechanism, existing methods can be divided into three categories. \textbf{1) Deep Embedded Clustering-based Methods:} These methods jointly optimize representation learning and clustering objectives. DEMVC~\cite{xu2020demvc} coordinates the clustering structures across views to exploit complementary information. MFLVC~\cite{xu2022mflvc} introduces feature-level and cluster-level contrastive learning to reduce interference from view-specific information, while CVCL~\cite{chen2023cvcl} aligns cluster assignments across views through contrastive learning. \textbf{2) Subspace Clustering-based Methods:} These methods project multi-view data into latent subspaces while preserving self-expression relationships. DMSC~\cite{abavisani2018dmsc} incorporates self-expression layers into autoencoders to explore multi-view subspace structures, and MvDSCN~\cite{zhu2019mvdscn} models subspace relationships in view-specific latent spaces. DCMVSC~\cite{yu2024deep} further couples representation learning under block-diagonal constraints with contrastive clustering. \textbf{3) Graph-based Methods:} These methods use graph structures to capture relationships among samples and guide multi-view clustering~\cite{chao2025global,huconsensus}. MAGCN~\cite{cheng2021magcn} captures node attributes and graph structures through graph convolution. More recently, DealMVC~\cite{yang2023dealmvc} uses similarity graphs to guide contrastive learning, and DIVIDE~\cite{lu2024divide} constructs informative contrastive pairs through random walks.

\subsection{ETF Geometry in Representation Learning}

An ETF consists of vectors with equal norms and pairwise inner products of equal magnitude.
This regular structure provides predefined geometric
directions that can serve as references for different classes or clusters. Existing studies have applied this geometry to representation learning
in different supervision settings. In supervised classification,
related methods constrain the geometry of class representations by fixing an ETF classifier or identifying an ETF structure closest to the current class means~\cite{yang2022inducingnc,markou2024guiding}. In generalized category discovery, NC-GCD~\cite{han2025ncgcd} uses known classes to establish
correspondences between samples and fixed ETF prototypes and further
discovers novel classes in unlabeled data. In semi-supervised multi-view
classification, NCPD-TSMVC~\cite{guo2026ncpdtsmvc} extracts prototype
priors from a classifier pretrained on labeled data to guide multi-view
representation learning for unlabeled samples. In multi-view
clustering, MAGIC~\cite{zhang2025magic} constructs fixed Max-Mahalanobis
anchors whose geometry
is equivalent to that of an ETF and learns a shared
representation through matrix reconstruction and alternating optimization.
Its fixed geometry serves as a reconstruction basis in the model. By
contrast, TSA-MVC treats perturbed ETF reference vectors as candidate
cluster directions and estimates soft assignments of samples to these vectors using nonlinear multi-view representations and information from neighbors.

\begin{figure*}[t]
    \centering
    \includegraphics[width=\textwidth]{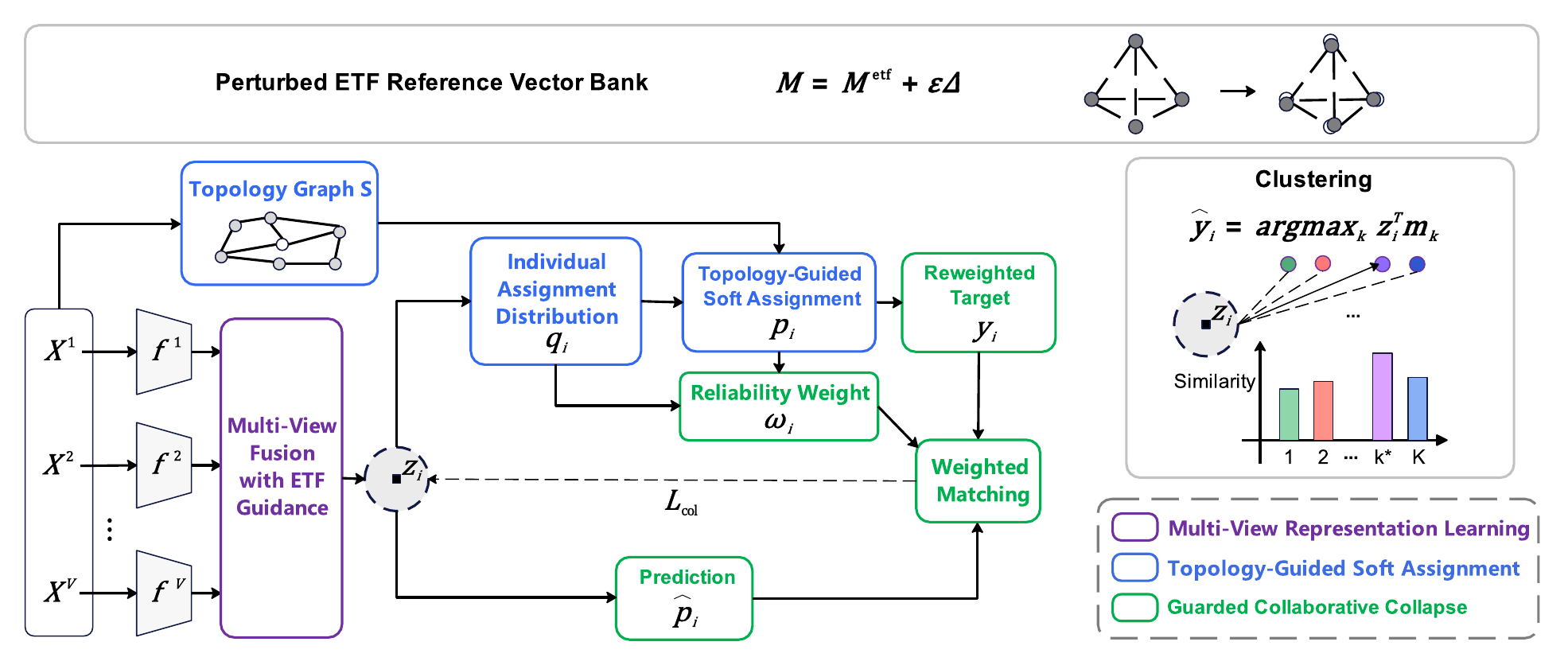}
    \caption{
    The overall framework of the proposed TSA-MVC method.
    Guarded Collaborative Collapse is activated after warm-up.
    }
    \label{fig:framework}
\end{figure*}

\section{Method}

\subsection{Overview}

The overall framework of TSA-MVC is shown in Figure~\ref{fig:framework}.
 Given a multi-view dataset
$\mathcal D=\{X^v\in\mathbb R^{N\times d_v}\}_{v=1}^{V}$ with $N$ samples,
$V$ views, and $K$ clusters, TSA-MVC first learns a fused representation from multiple views under the guidance of perturbed ETF reference vectors. 
Individual assignment distributions derived from sample
representations and perturbed ETF reference vectors are aggregated with local topology information to generate topology-guided soft assignments. 
Based on these assignments, TSA-MVC performs guarded collaborative collapse to optimize the fused representation while reducing the influence of unreliable assignments.
Finally, the assignment of samples to the corresponding ETF directions is determined by the learned representation, giving the clustering results.

\subsection{Multi-View Fusion with ETF Guidance}
Multi-View Fusion with ETF Guidance aims to learn a fused representation from multiple views
by exploiting the similarities between view-specific representations and perturbed ETF reference vectors. Given view-specific representations
$\{z_i^v\}_{v=1}^{V}$, this module evaluates the compatibility of each view
with the shared perturbed ETF geometry and adaptively aggregates different views.
The resulting fused representation $z_i$ is used for subsequent assignment
learning.

Before training, we construct an ETF template:
\begin{equation}
M^{\mathrm{etf}}
=
\sqrt{\frac{K}{K-1}}\,
U\left(I_K-\frac{1}{K}\mathbf{1}\mathbf{1}^{\top}\right),
\label{eq:etf_template}
\end{equation}
where $I_K$ is the $K\times K$ identity matrix, $\mathbf{1}$ is the all-ones
vector, and $U\in\mathbb{R}^{d\times K}$ satisfies $U^\top U=I_K$ with
$d\geq K$.

To introduce slight diversity while preserving the separation property of ETF
directions, we perturb the template:
\begin{equation}
M=M^{\mathrm{etf}}+\epsilon\Delta
=[m_1,\ldots,m_K]\in\mathbb{R}^{d\times K}.
\label{eq:anchor_bank}
\end{equation}
Here, $\Delta$ denotes the perturbation matrix and
$\epsilon$ controls the perturbation scale. The reference vector bank $M$
remains fixed during training, and each $m_k$ represents a candidate cluster
direction.

Each view is standardized independently. The $v$-th
view of the $i$-th sample is encoded as:
\begin{equation}
z_i^v=
\frac{f^v(\tilde x_i^v)}
{\|f^v(\tilde x_i^v)\|_2}.
\end{equation}

To measure the contribution of each view, TSA-MVC computes the largest inner
product between its representation and the perturbed ETF reference vectors:
\begin{equation}
\ell_i^v=
\max_{k\in\{1,\ldots,K\}}
{z_i^v}^{\top}m_k .
\label{eq:view_fusion_score}
\end{equation}

The resulting scores are normalized across views to obtain adaptive fusion weights:
\begin{equation}
a_i^v=
\frac{\exp(\ell_i^v/\tau_f)}
{\sum_{u=1}^{V}\exp(\ell_i^u/\tau_f)},
\label{eq:view_weight}
\end{equation}
where $\tau_f$ controls the concentration of the weights.

Finally, the fused representation is obtained by weighted aggregation:
\begin{equation}
z_i=
\frac{\sum_{v=1}^{V}a_i^v z_i^v}
{\left\Vert\sum_{v=1}^{V}a_i^v z_i^v\right\Vert_2}.
\label{eq:fused_representation}
\end{equation}

The fused representation integrates complementary information from multiple
views under the geometric guidance of the perturbed ETF reference vectors.

\subsection{Topology-Guided Soft Assignment}

Topology-Guided Soft Assignment estimates a soft assignment distribution
over the perturbed ETF reference vectors for each fused representation
by incorporating local topology information. Given the fused
representation $z_i$, TSA-MVC first computes an individual assignment
distribution over the $K$ perturbed ETF reference vectors and then
aggregates the assignment distributions of its neighbors. The resulting distribution $p_i$ serves as the topology-guided soft assignment used in Guarded Collaborative Collapse.

To provide local topology information, we first construct an initial topology
graph  from the multi-view observations. Let $\hat{x}_i^v$ denote the standardized feature of the $i$-th sample
in the $v$-th view after $\ell_2$ normalization. We construct the raw affinity
matrix $A_{\mathrm{raw}}\in\mathbb{R}^{N\times N}$ by averaging
pairwise cosine similarities across views and clipping negative values
to zero:
\begin{equation}
(A_{\mathrm{raw}})_{ij}
=
\max\left(
\frac{1}{V}
\sum_{v=1}^{V}
(\hat{x}_i^v)^\top \hat{x}_j^v,
0
\right).
\label{eq:raw_affinity}
\end{equation}

Let $\mathcal{N}_i^{(k_g)}$ denote the indices of entries larger than the
$k_g$-th largest entry in the $i$-th row of $A_{\mathrm{raw}}$. We construct a directed sparse affinity
matrix as
\begin{equation}
\widetilde{S}_{ij}
=
(A_{\mathrm{raw}})_{ij}
\mathbb{I}\!\left[
j\in\mathcal{N}_i^{(k_g)}
\right].
\label{eq:initial_sparsification}
\end{equation}
The initial topology graph is obtained from
\begin{equation}
S^{(0)}
=
\frac{1}{2}
\left(
\widetilde{S}+\widetilde{S}^{\top}
\right).
\label{eq:initial_graph}
\end{equation}

Based on the fused representation $z_i$, TSA-MVC first computes an individual
assignment distribution over the perturbed ETF reference vectors:
\begin{equation}
q_i
=
\operatorname{softmax}
\left(
\frac{z_i^\top M}{\tau_1}
\right),
\label{eq:individual_assignment}
\end{equation}
where $\tau_1$ controls the sharpness of the assignment distribution.

The individual assignment distribution $q_i$ only reflects the assignment inferred
from the $i$-th sample. To incorporate local topology information, TSA-MVC further aggregates
the assignment distributions of the neighbors of the corresponding sample. For a mini-batch of
$B$ samples, we extract the corresponding subgraph from $S$ and add
self-loops to obtain $S^B$. We then normalize each row of $S^B$ and denote
the resulting matrix by $\bar{S}^B$. The neighborhood assignment distribution
is computed as
\begin{equation}
\tilde{q}_i
=
\sum_{j=1}^{B}
\bar{S}^{B}_{ij}q_j.
\label{eq:neighbor_assignment}
\end{equation}

Finally, individual and neighborhood distributions are combined to obtain $p_i$ according to the following formula:
\begin{equation}
p_i
=
\alpha q_i
+
(1-\alpha)\tilde{q}_i,
\label{eq:soft_assignment}
\end{equation}
where $\alpha$ balances their relative contributions.

\subsection{Guarded Collaborative Collapse}

Guarded Collaborative Collapse consists of a collaborative collapse
loss and a safeguard module. The collaborative collapse loss
feeds topology-guided assignment information back into representation
learning by matching a prediction distribution derived from $z_i$ to an assignment target. 
The safeguard module comprises warm-up, capacity reweighting, and
reliability weighting.
Warm-up delays the activation of the collaborative collapse loss, capacity reweighting prevents mini-batch assignments from
concentrating on a few perturbed ETF reference vectors, and reliability weighting
reduces the influence of uncertain assignment targets.

For a mini-batch of $B$ samples, we stack the topology-guided assignments into
$P_B\in\mathbb{R}^{B\times K}$, whose $i$-th row is $p_i$. Although each row is normalized over the $K$ perturbed ETF reference vectors, the assignments within a mini-batch may still concentrate on only a few of them. To alleviate this concentration, the safeguard module first
sharpens the assignment scores as follows:
\begin{equation}
(Q_B)_{ik}
=
(P_B)_{ik}^{1/\tau_{\mathrm{sharp}}},
\label{eq:sharpening}
\end{equation}
where $\tau_{\mathrm{sharp}}>0$ is a temperature parameter that controls
the sharpness of the assignment distribution.

Inspired by online balanced prototype assignment~\cite{caron2020swav}, we then
apply the
capacity reweighting~\cite{cuturi2013sinkhorn}:
\begin{equation}
P_B^{\mathrm{cr}}
=
\mathcal{C}_1(Q_B).
\label{eq:capacity_reweighting}
\end{equation}
The operator $\mathcal{C}_1$ first normalizes the total sum of all entries, then rescales the sum of each column and the sum of each row to $1/K$ and $1/B$, respectively, and
finally normalizes each row to obtain a valid probability distribution. This
operation reduces excessive concentration on a subset of perturbed ETF reference
vectors. The matrix operations are
provided in the supplementary material.

Let $p_i^{\mathrm{cr}}$ denote the $i$-th row of
$P_B^{\mathrm{cr}}$. After the warm-up stage, we form the assignment target by applying
stop-gradient to the refined distribution:
\begin{equation}
y_i
=
\operatorname{sg}
\left(
p_i^{\mathrm{cr}}
\right),
\label{eq:assignment_target}
\end{equation}
where $\operatorname{sg}(\cdot)$ denotes the stop-gradient operator.

Meanwhile, the fused representation produces a prediction distribution over
the same reference vector bank:
\begin{equation}
\hat{p}_i
=
\operatorname{softmax}
\left(
\frac{z_i^\top M}{\tau_2}
\right),
\label{eq:prediction}
\end{equation}
where $\tau_2$ is the prediction temperature. This distribution provides the prediction path of collaborative collapse.

Since the reliability of assignment targets may vary across samples, TSA-MVC
determines the contribution of each sample using both assignment consistency
and assignment confidence:
\begin{equation}
\omega_i
=
\left[
1-\operatorname{JS}(p_i,q_i)
\right]
\left[
\min\left(
1,
\frac{\max_k p_{ik}}{\xi_t}
\right)
\right]^{\beta},
\label{eq:reliability}
\end{equation}
where $\operatorname{JS}(\cdot,\cdot)$ denotes the Jensen--Shannon divergence,
$\xi_t$ is an epoch-dependent confidence threshold, and $\beta$ controls the
degree to which low-confidence samples are downweighted. A larger reliability weight is obtained when the individual assignment
$q_i$ is consistent with the topology-guided assignment $p_i$ and
$p_i$ exhibits high confidence in one of the perturbed ETF reference vectors.

Using the assignment target $y_i$, the prediction distribution $\hat{p}_i$,
and reliability weight $\omega_i$, the collaborative collapse loss is
defined as
\begin{equation}
\mathcal{L}_{\mathrm{col}}
=
\frac{
\sum_{i=1}^{B}
\omega_i
D_{\mathrm{KL}}
\left(
y_i\,\|\,\hat{p}_i
\right)
}{
\sum_{i=1}^{B}\omega_i+\varepsilon
},
\label{eq:collapse_loss}
\end{equation}
where $D_{\mathrm{KL}}(\cdot\|\cdot)$ denotes the Kullback--Leibler
divergence, and $\varepsilon>0$ prevents division by zero. Because no gradient is propagated through $y_i$,
$\mathcal{L}_{\mathrm{col}}$ updates the fused representation only
through the prediction distribution $\hat{p}_i$ and the reliability weight $\omega_i$.

\subsection{Topology Graph Maintenance}

The initial topology graph is constructed from the original multi-view
observations and therefore mainly captures relationships in the input space.
As training proceeds, the fused representations and prediction distributions
provide increasingly informative clustering evidence. Therefore, TSA-MVC
keeps the initial graph fixed during the early stage, refines it using the
learned representations and prediction distributions during the middle stage,
and fixes it again in the final stage.

For each sample pair, the graph refinement score combines similarity in the
representation space and agreement in the assignment space:
\begin{equation}
R_{ij}
=
\left[
\max\left(
(\hat{p}_i\hat{p}_j^\top)
(z_i^\top z_j),
0
\right)
\right]^2,
\label{eq:refinement_score}
\end{equation}
where $z_i^\top z_j$ measures representation similarity, while
$\hat{p}_i\hat{p}_j^\top$ measures the agreement between their prediction
distributions. 

Let $\mathcal{I}_i^{(k_g)}$ denote the indices of the largest $k_g$ entries
in the $i$-th row of $R$. The sparse refinement matrix is constructed as
\begin{equation}
\bigl(\widetilde{S}_{\mathrm{new}}\bigr)_{ij}
=
R_{ij}
\mathbb{I}\!\left[
j\in\mathcal{I}_i^{(k_g)}
\right].
\label{eq:refined_sparsification}
\end{equation}

The updated topology graph $S_{\mathrm{new}}$ is obtained as
\begin{equation}
S_{\mathrm{new}}
=
\frac{1}{2}
\left(
\widetilde{S}_{\mathrm{new}}
+
\widetilde{S}_{\mathrm{new}}^{\top}
\right).
\label{eq:refined_graph}
\end{equation}

To incorporate the learned clustering structure without discarding the
structural evidence provided by the original observations, TSA-MVC maintains
the topology graph through graph refinement and partial reset. Let
$\mathcal{T}_{\mathrm{ref}}$ and $\mathcal{T}_{\mathrm{reset}}$ denote the
predefined epochs for graph refinement and partial reset, respectively. Let
$T_{\mathrm{final}}$ denote the last epoch at which graph maintenance is
performed. The parameters $\eta$ and $\lambda_r$ control the mixing ratios
of refinement and reset, respectively. The procedure is summarized
in Algorithm~\ref{alg:graph_schedule}.

\begin{algorithm}[htbp]
\caption{Topology Graph Maintenance}
\label{alg:graph_schedule}
\begin{algorithmic}[1]
\Require Current graph $S$, raw affinity matrix
$A_{\mathrm{raw}}$, epoch $t$
\If{$t\leq T_{\mathrm{final}}$}
    \If{$t\in\mathcal{T}_{\mathrm{ref}}$}
        \State Compute $\widetilde{S}_{\mathrm{new}}$ according to
        Eq.~\eqref{eq:refined_sparsification}
        \State Compute $S_{\mathrm{new}}$ according to Eq.~\eqref{eq:refined_graph}
        \State $S\gets\eta S+(1-\eta)S_{\mathrm{new}}$
    \EndIf
    \If{$t\in\mathcal{T}_{\mathrm{reset}}$}
        \State $S\gets\lambda_rS+(1-\lambda_r)A_{\mathrm{raw}}$
    \EndIf
\EndIf
\State \Return $S$
\end{algorithmic}
\end{algorithm}

Graph refinement incorporates relationships inferred from the current
representations and prediction distributions, whereas partial reset prevents
the maintained graph from drifting too far from the structural evidence in
the original inputs. 
For $t>T_{\mathrm{final}}$, the topology graph remains fixed during the remaining optimization. 
The detailed schedules for graph refinement,
partial reset, and final freezing are provided in the supplementary material.

\subsection{Objective Function}

The objective function of TSA-MVC combines graph-weighted contrastive
learning, collaborative collapse, and assignment balance.

The topology graph provides pairwise supervision for the fused
representations. 
For a mini-batch of $B$ samples, we define $s_{ij}$ as the similarity
between the $i$-th and $j$-th samples, and $\pi_{ij}$ as the
normalized similarity weight of the $j$-th sample with respect
to the $i$-th sample:

\begin{equation}
s_{ij}
=
\frac{z_i^\top z_j}{\tau_c},
\qquad
\pi_{ij}
=
\frac{\exp(s_{ij})}
{\sum_{u=1}^{B}\exp(s_{iu})},
\label{eq:contrastive_probability}
\end{equation}
where $\tau_c$ is the contrastive temperature. The graph-weighted
contrastive loss is defined as
\begin{equation}
\mathcal{L}_{\mathrm{con}}
=
-
\frac{
\sum_{i,j=1}^{B}
S^{B}_{ij}\log\pi_{ij}
}{
\sum_{i,j=1}^{B}
S^{B}_{ij}
+
\varepsilon
}.
\label{eq:contrastive_loss}
\end{equation}
Here, $S^{B}_{ij}$ weights the contribution of sample pair $(i,j)$,
encouraging pairs with stronger graph affinities to remain close in the
fused representation space.

To prevent the aggregated assignments from concentrating on only a few
perturbed ETF reference vectors, we compute the mini-batch mean assignment as
\begin{equation}
\bar{p}
=
\frac{1}{B}
\sum_{i=1}^{B}p_i,
\label{eq:mean_assignment}
\end{equation}
 and then the balance regularizer is defined as
\begin{equation}
\mathcal{L}_{\mathrm{bal}}
=
\sum_{k=1}^{K}
\bar{p}_k\log\bar{p}_k.
\label{eq:balance_loss}
\end{equation}
Minimizing $\mathcal{L}_{\mathrm{bal}}$ increases the entropy of the
mini-batch mean assignment, thereby encouraging more balanced aggregated
use of the perturbed ETF reference vectors.

Together with the collaborative collapse loss defined in Eq.~\eqref{eq:collapse_loss}, the overall
objective function is defined as
\begin{equation}
\mathcal{L}
=
\lambda_{\mathrm{con}}\mathcal{L}_{\mathrm{con}}
+
\lambda_{\mathrm{col}}\mathcal{L}_{\mathrm{col}}
+
\lambda_{\mathrm{bal}}\mathcal{L}_{\mathrm{bal}},
\label{eq:overall_objective}
\end{equation}
where $\lambda_{\mathrm{con}}$, $\lambda_{\mathrm{col}}$, and $\lambda_{\mathrm{bal}}$
control the relative contributions of graph-weighted contrastive learning,
collaborative collapse, and assignment balance, respectively. Detailed parameter
settings and training schedules are provided in the supplementary material.

After training, the cluster label of the $i$-th sample is determined by the perturbed ETF
reference vector with the largest inner product:
\begin{equation}
\hat{y}_i
=
\arg\max_{k\in\{1,\ldots,K\}}
z_i^\top m_k.
\label{eq:cluster_prediction}
\end{equation}

\begin{table*}[!t]
\centering

\begin{tabular*}{\textwidth}{
@{\extracolsep{\fill}}lccccccccc@{}
}
\toprule
\multirow{2}{*}{Method}
& \multicolumn{3}{c}{Handwritten}
& \multicolumn{3}{c}{UCI-Digit}
& \multicolumn{3}{c}{Wiki\_fea} \\
\cmidrule(lr){2-4}\cmidrule(lr){5-7}\cmidrule(lr){8-10}
& ACC & NMI & ARI & ACC & NMI & ARI & ACC & NMI & ARI \\
\midrule
SCMVC
& \underline{92.16} & 84.95 & \underline{83.37}
& \underline{91.62} & 84.20 & \underline{82.44}
& 55.32 & 48.52 & 39.36 \\
DeepMVC
& 85.46 & \underline{88.27} & 81.77
& 79.24 & 79.31 & 70.65
& \underline{55.91} & 51.53 & \underline{41.02} \\
CVCL
& 83.90 & 84.50 & 78.07
& 87.60 & 84.06 & 79.16
& 42.35 & 26.36 & 20.59 \\
MFLVC
& 82.62 & 81.76 & 74.53
& 86.56 & 82.81 & 78.14
& 54.70 & 49.42 & 39.45 \\
GCFAggMVC
& 81.09 & 80.43 & 72.30
& 88.91 & \underline{84.56} & 79.56
& 51.79 & 49.30 & 36.52 \\
SSLNMVC
& 79.78 & 78.27 & 70.29
& 88.75 & 84.33 & 80.51
& 49.61 & 46.23 & 34.07 \\
DealMVC
& 72.83 & 73.15 & 62.44
& 76.29 & 74.98 & 66.25
& 45.81 & 38.69 & 29.02 \\
MAGIC
& 77.91 & 71.30 & 64.04
& 84.28 & 76.28 & 71.92
& 53.78 & \underline{51.72} & 41.00 \\
\midrule
TSA-MVC
& \textbf{96.45} & \textbf{92.71} & \textbf{92.24}
& \textbf{92.89} & \textbf{86.62} & \textbf{85.10}
& \textbf{56.88} & \textbf{53.64} & \textbf{43.88} \\
\midrule
\multirow{2}{*}{Method}
& \multicolumn{3}{c}{Caltech101-20}
& \multicolumn{3}{c}{Prokaryotic}
& \multicolumn{3}{c}{COIL20} \\
\cmidrule(lr){2-4}\cmidrule(lr){5-7}\cmidrule(lr){8-10}
& ACC & NMI & ARI & ACC & NMI & ARI & ACC & NMI & ARI \\
\midrule
SCMVC
& 42.72 & 55.51 & 33.33
& 52.43 & 23.89 & 15.97
& \textbf{76.60} & \underline{83.57} & \underline{70.85} \\
DeepMVC
& 35.32 & 56.92 & 26.89
& 49.04 & 24.71 & 15.19
& 70.00 & 78.83 & 62.30 \\
CVCL
& 33.44 & 54.84 & 23.13
& 49.78 & 6.49 & 2.84
& 64.38 & 74.69 & 55.60 \\
MFLVC
& 40.35 & \underline{59.29} & 31.67
& 49.35 & 23.58 & 13.68
& 50.53 & 70.12 & 46.49 \\
GCFAggMVC
& 38.40 & 58.30 & 27.74
& 47.17 & 22.99 & 12.61
& \underline{76.51} & 82.97 & 70.18 \\
SSLNMVC
& 34.99 & 58.29 & 25.90
& 45.23 & 20.38 & 11.65
& 56.03 & 71.39 & 49.55 \\
DealMVC
& \underline{48.51} & 57.46 & \textbf{45.04}
& 51.60 & 20.65 & 15.32
& 46.23 & 63.18 & 39.37 \\
MAGIC
& 33.13 & 44.73 & 21.77
& \underline{55.70} & \underline{31.68} & \underline{19.77}
& 58.83 & 73.82 & 50.42 \\
\midrule
TSA-MVC
& \textbf{49.74} & \textbf{61.10} & \underline{40.35}
& \textbf{55.77} & \textbf{31.77} & \textbf{20.22}
& 75.74 & \textbf{84.67} & \textbf{71.89} \\
\bottomrule
\end{tabular*}
\caption{Mean clustering results (\%) on six benchmark datasets.
Best and second-best results are bold and underlined, respectively.}
\label{tab:main_results}
\end{table*}

\section{Experiments}

\subsection{Experimental Setup}

\paragraph{Datasets.}
We evaluate TSA-MVC on six commonly used multi-view datasets:
Handwritten and UCI-Digit, which are two benchmark configurations derived
from the UCI Multiple Features dataset~\cite{duin1998multiple};
Wiki\_fea~\cite{rasiwasia2010crossmodal};
Caltech101-20~\cite{li2015largescale};
Prokaryotic~\cite{brbic2018multiview};
and COIL20~\cite{nene1996coil20}.
Detailed statistics and descriptions of the datasets are provided in the
supplementary material.

\paragraph{Baselines.}
We group the baselines into four categories according to their modeling mechanisms. DeepMVC~\cite{trosten2023deepmvc} and SSLNMVC~\cite{sslnmvc_ieee} represent
deep methods based on self-supervised representation learning and semantic label learning.
MFLVC~\cite{xu2022mflvc}, CVCL~\cite{chen2023cvcl}, and SCMVC~\cite{wu2024scmvc} represent
cross-view contrastive learning methods. GCFAggMVC~\cite{yan2023gcfagg} and
DealMVC~\cite{yang2023dealmvc} explicitly exploit graph structures for feature aggregation or
contrastive calibration. MAGIC~\cite{zhang2025magic} represents the fixed geometry approach most
closely related to TSA-MVC. 

\paragraph{Settings.}
TSA-MVC is implemented in PyTorch and trained on an NVIDIA GeForce RTX 5090 GPU. We use the Adam optimizer~\cite{kingma2015adam} for 200 epochs, with an
initial learning rate of $10^{-3}$ and a weight decay of $10^{-4}$.
Implementation details are provided in the supplementary material. 
All experiments are repeated ten times, and the mean value of each
metric is reported.

\subsection{Experimental Results}

We evaluate clustering performance using accuracy (ACC), 
normalized mutual information (NMI)~\cite{strehl2002cluster}, and adjusted Rand
index (ARI)~\cite{hubert1985comparing}. As shown in Table~\ref{tab:main_results}, TSA-MVC achieves the best results in 16 of the 18 comparisons. In particular, TSA-MVC achieves a relative ACC improvement of 4.65\%
over the second-best method on Handwritten. These results demonstrate the superiority of the proposed method over the compared methods.

\subsection{Ablation Studies}

To evaluate the effectiveness of the designed components, we conduct
ablation studies on ETF Guidance, Topology-Guided Soft Assignment, Guarded Collaborative
Collapse, and Topology Graph Maintenance. 

\begin{table}[htbp]
\centering
\begin{tabular*}{\columnwidth}{
@{\extracolsep{\fill}}ccccccc@{}}
\toprule
EG & TGSA & GCC & TGM & ACC & NMI & ARI \\
\midrule
& $\checkmark$ & $\checkmark$ & $\checkmark$
& 93.05 & 90.43 & 88.50 \\

$\checkmark$ & & $\checkmark$ & $\checkmark$
& 85.34 & 82.96 & 77.12 \\

$\checkmark$ & $\checkmark$ & & $\checkmark$
& 75.86 & 73.52 & 64.41 \\

$\checkmark$ & $\checkmark$ & $\checkmark$ &
& 87.12 & 87.36 & 81.92 \\

$\checkmark$ & $\checkmark$ & $\checkmark$ & $\checkmark$
& \textbf{96.45} & \textbf{92.71} & \textbf{92.24} \\
\bottomrule
\end{tabular*}
\caption{Component ablation on Handwritten. EG, TGSA, GCC, and TGM denote
ETF Guidance, Topology-Guided Soft Assignment, Guarded Collaborative
Collapse, and Topology Graph Maintenance. Best results are in bold.}
\label{tab:mechanism_analysis_handwritten}
\end{table}

From Table~\ref{tab:mechanism_analysis_handwritten}, we find that removal of any component leads to a consistent performance decline. Guarded Collaborative Collapse has the
largest impact: removing it reduces ACC by 21.35\% and ARI by 30.17\%,
showing that feeding topology-guided assignments back into representation
learning is important. Topology-Guided Soft Assignment and Topology Graph Maintenance also contribute substantially to performance, as their removal results in relative ACC drops of 11.52\% and 9.67\%. These results confirm the benefits of
incorporating neighborhood assignment information and refining
the topology graph. Replacing perturbed ETF reference vectors with random
directions produces a smaller but consistent degradation across all three
metrics, further supporting the effectiveness of structured ETF guidance.

To determine whether collaborative collapse is effective on its own or requires the proposed safeguard module,
we decompose Guarded Collaborative Collapse into the collaborative collapse loss and the safeguard module comprising warm-up, capacity reweighting, and reliability weighting.

\begin{table}[htbp]
\centering
\begin{tabular*}{0.96\columnwidth}{
@{\extracolsep{\fill}}ccccc@{}}
\toprule
CC & SG & ACC & NMI & ARI \\
\midrule
&
& 75.86
& 73.52
& 64.41 \\

$\checkmark$
&
& 29.23
& 48.67
& 24.04 \\

$\checkmark$
& $\checkmark$
& \textbf{96.45}
& \textbf{92.71}
& \textbf{92.24} \\
\bottomrule
\end{tabular*}
\caption{
Ablation of the collaborative collapse loss and safeguard module
on Handwritten. CC and SG denote the collaborative collapse loss
and safeguard module, respectively. The best results are shown in bold.
}
\label{tab:guarded_collapse_ablation}
\end{table}

As shown in Table~\ref{tab:guarded_collapse_ablation}, enabling the collaborative collapse loss alone causes severe performance
degradation compared to enabling both, with ACC decreasing from
$96.45\%$ to $29.23\%$; NMI and ARI exhibit the same pattern. Once the
safeguard module is introduced, all three metrics improve substantially,
and the full model achieves the best performance. These results indicate
that the benefit of collaborative collapse does not arise from the collaborative collapse loss alone, but from its collaboration with the safeguard module.

\begin{figure*}[t]
\centering
\begin{minipage}[t]{0.49\textwidth}
\centering
\includegraphics[width=\linewidth]{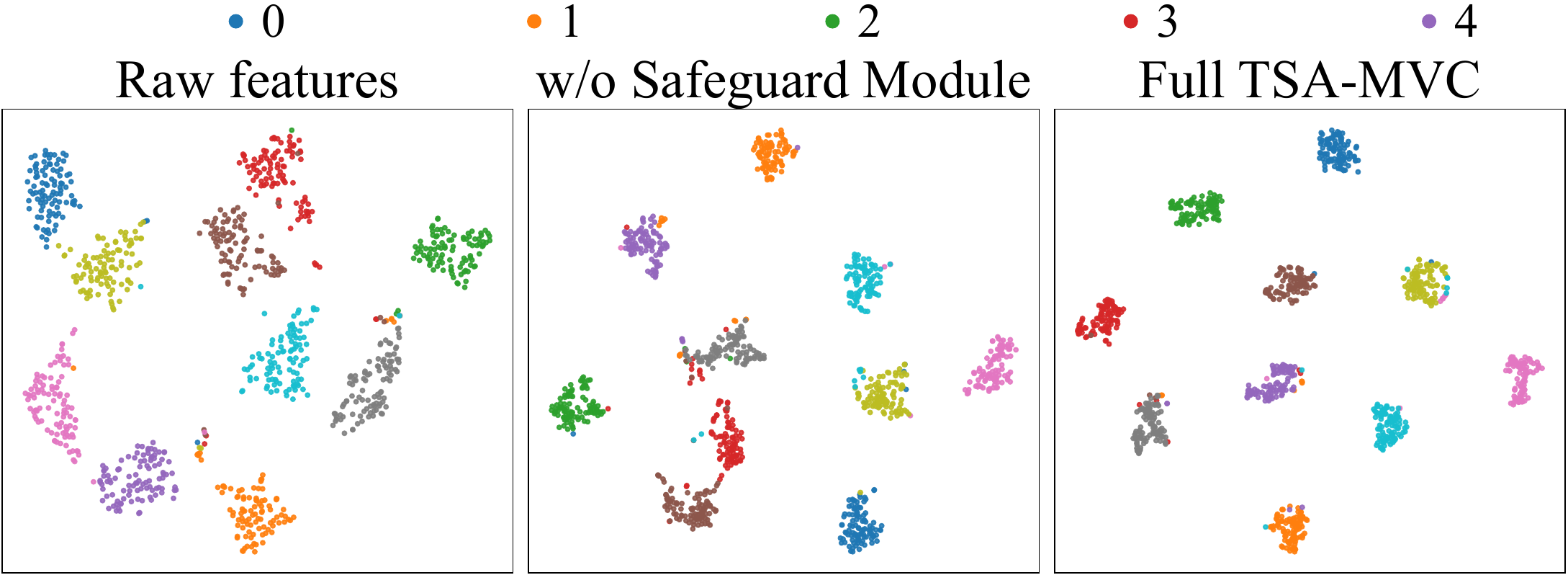}
\centerline{ (a) Handwritten}
\end{minipage}\hfill
\begin{minipage}[t]{0.49\textwidth}
\centering
\includegraphics[width=\linewidth]{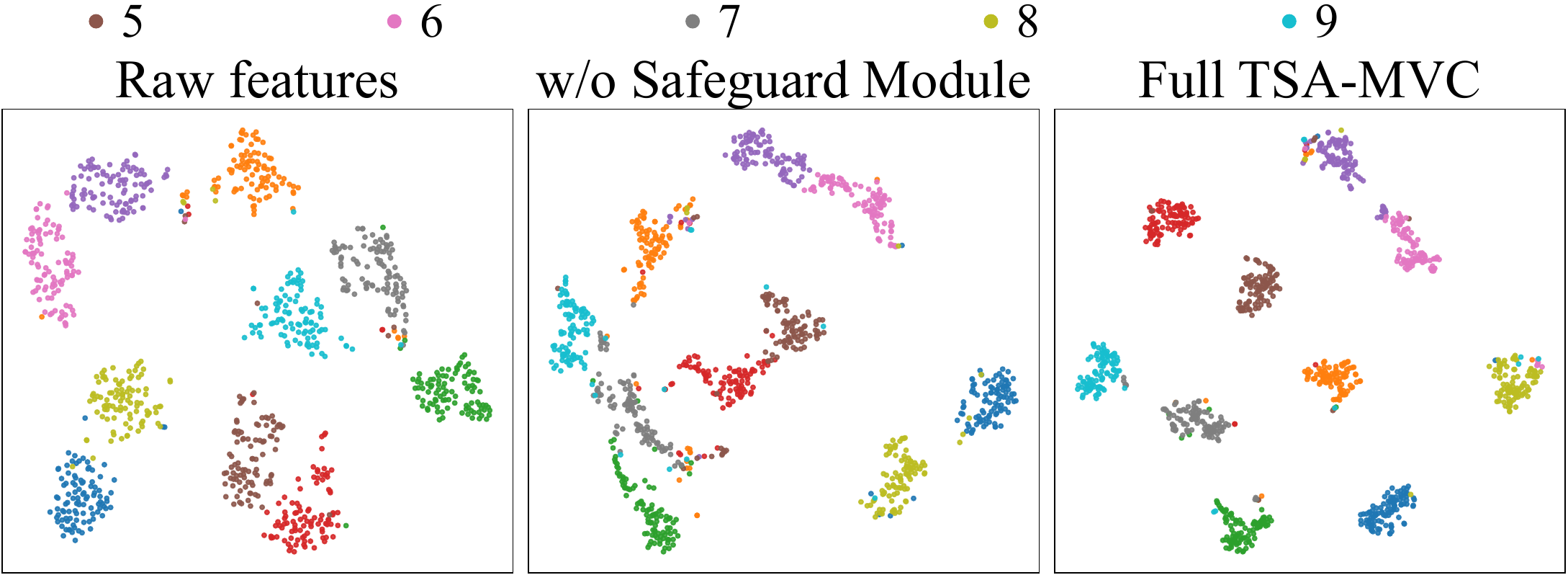}
\centerline{ (b) UCI-Digit}
\end{minipage}
\caption{t-SNE visualizations of the raw input features, the representations
learned without the safeguard module, and the representations learned by
the full TSA-MVC, shown from left to right.}
\label{fig:representation_visualization}
\end{figure*}

\subsection{Geometry Analysis of Learned Representations}

To examine whether guarded collaborative collapse produces the class geometry, we
computed class centers from the learned representations and evaluated their
agreement with the perturbed ETF reference vectors.
We compare the geometry obtained with the complete design against the geometries obtained after removing the collaborative collapse loss or the safeguard module.

We used three metrics to evaluate the agreement between the geometry of the learned class centers and the perturbed ETF reference vectors. Compact measures the concentration of samples within each class, RefAlign measures the alignment between class centers and their matched reference vectors, and RefGap measures the discrepancy between their relational structures. 
Higher Compact
and RefAlign and lower RefGap are preferred. Detailed definitions are provided
in the supplementary material.

\begin{figure}[ht]
    \centering
    \includegraphics[width=\columnwidth]
    {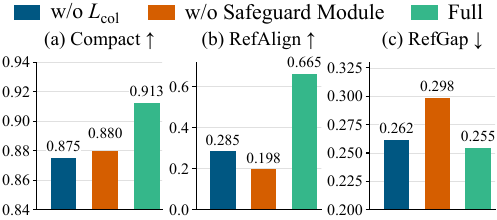}
    \caption{Geometry diagnostics on UCI-Digit for TSA-MVC without
    $\mathcal{L}_{\mathrm{col}}$, TSA-MVC without the safeguard module,
    and Full TSA-MVC.}
    \label{fig:geometry_analysis}
\end{figure}

As shown in Figure~\ref{fig:geometry_analysis}, removing
collaborative collapse loss or the safeguard module reduces Compact and
RefAlign while increasing RefGap. The consistent degradation across all three
metrics indicates that both are important for bringing the learned class
geometry into closer agreement with the perturbed ETF reference vectors.

\subsection{Visualization}

To complement the quantitative ablation and geometry analysis, we visualize the raw input features alongside the representations
learned by the full model and its variant without the safeguard module. As shown in
Figure~\ref{fig:representation_visualization}, the full model produces
more compact clusters and clearer inter-cluster separation than the
variant without the safeguard module. This visual evidence is consistent
with the preceding quantitative results, indicating that the safeguard
module helps collaborative collapse learn more discriminative
representations.

\subsection{Parameter Sensitivity Analysis}

We assess sensitivity of the method to the mixing coefficient of assignment $\alpha$ and the neighborhood budget $k_g$ by varying each parameter individually while keeping the other fixed.

\begin{figure}[htbp]
\centering
\includegraphics[width=\columnwidth]
{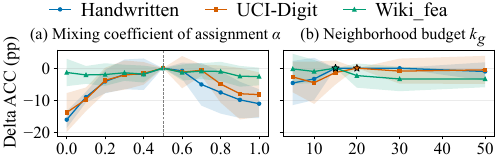}
\caption{Sensitivity to $\alpha$ and $k_g$. The curves show changes
relative to the default settings in mean ACC, while the shaded
regions indicate the standard deviation. The dashed line
and stars mark the default settings.}
\label{fig:parameter_sensitivity}
\end{figure}

Figure~\ref{fig:parameter_sensitivity} shows that ACC varies with $\alpha$ in the
test range, but remains relatively stable for $\alpha\in[0.4,0.6]$ and reaches its highest average
at $\alpha=0.5$. In contrast, performance varies only slightly across different values of $k_g$,
indicating that the model is relatively robust to the size of the neighborhood within the test range.

\section{Conclusion}

We proposed TSA-MVC, a deep multi-view clustering method guided by
perturbed ETF reference vectors. TSA-MVC uses local topology information to estimate topology-guided soft assignments. These topology-guided soft assignments are refined into assignment
targets for collaborative collapse, while the
safeguard module reduces the influence of uncertain assignments on
representation learning. Experiments on six benchmark datasets show that TSA-MVC outperforms
existing methods. Ablation studies demonstrate the
effectiveness of the main components, while the geometry analysis
shows that guarded collaborative collapse yields cluster centers that
match the geometry of the perturbed ETF reference vectors well. 

\section*{Acknowledgments}
This work was supported in part by the National Natural Science Foundation of
China (Grant Nos. 62276079 and 62676121) and the Project for Collaborative
Scientific and Technological Innovation in the Yellow River Basin
(Grant No. YDZX2026042).

\bibliography{references}

\clearpage
\setcounter{table}{0}
\setcounter{figure}{0}
\setcounter{algorithm}{0}
\setcounter{equation}{0}
\renewcommand{\thetable}{S\arabic{table}}
\renewcommand{\thefigure}{S\arabic{figure}}
\renewcommand{\thealgorithm}{S\arabic{algorithm}}
\renewcommand{\theequation}{S\arabic{equation}}

\twocolumn[{
  \vskip 0.625in minus 0.125in
  \centering
  {\LARGE\bfseries Supplementary Material\par}
  \vskip 0.1in minus 0.05in
  \vskip 1em
}]

\section{Training Procedure}

\begin{algorithm}[H]
\caption{Training Procedure of TSA-MVC}
\label{alg:supp_training}
\begin{algorithmic}[1]
\Require Multi-view dataset $\{X^v\}_{v=1}^{V}$, number of clusters $K$, number of epochs $T$
\Ensure Cluster assignments $\hat{Y}$
        \State Standardize the views, construct $M$, and initialize the view-specific encoders $\{f^v\}_{v=1}^{V}$ and topology graph $S$.
\For{$t=1$ to $T$}
    \For{each mini-batch $\mathcal{B}$}
        \State Fuse the view-specific representations under the guidance of $M$ to obtain $z_i$.
        \State Compute the topology-guided soft assignment $p_i$ and reliability weight $\omega_i$.
        \State Compute $\mathcal{L}_{\mathrm{con}}$ and $\mathcal{L}_{\mathrm{bal}}$.
        \If{$t\geq T_{\mathrm{start}}$}
            \State Construct the assignment target $y_i$ from $p_i$ and compute $\hat p_i$ from $z_i$.
            \State Compute $\mathcal{L}_{\mathrm{col}}$ by matching $y_i$ with $\hat p_i$, weighted by $\omega_i$.
        \EndIf
        \State Update $\{f^v\}_{v=1}^{V}$ using the current training loss.
    \EndFor
    \If{graph maintenance is scheduled}
        \State Update $S$.
    \EndIf
\EndFor
\State Obtain $\hat{Y}$ by matching the final fused representations to the perturbed ETF reference vectors.
\State\Return $\hat{Y}$
\end{algorithmic}
\end{algorithm}

\section{Additional Method Details}

\subsection{Capacity Reweighting Operator}
For $P_B\in\mathbb{R}^{B\times K}$, TSA-MVC first computes
$(Q_B)_{ik}=(P_B)_{ik}^{1/\tau_{\mathrm{sharp}}}$. It then applies capacity
reweighting to obtain $P_B^{\mathrm{cr}}=\mathcal C_1(Q_B)$, where
$\mathcal C_1$ is defined for strictly positive matrices $Q\in\mathbb{R}^{B\times K}$ by
\begin{equation}
\begin{aligned}
z_Q&=\sum_{b=1}^{B}\sum_{\ell=1}^{K}Q_{b\ell},
&\bar Q_{ik}&=Q_{ik}/z_Q,\\
c_k&=\sum_{b=1}^{B}\bar Q_{bk},
&Q^{\mathrm{col}}_{ik}&=\bar Q_{ik}\frac{1/K}{c_k},\\
\rho_i&=\sum_{\ell=1}^{K}Q^{\mathrm{col}}_{i\ell},
&Q^{\mathrm{row}}_{ik}&=Q^{\mathrm{col}}_{ik}\frac{1/B}{\rho_i},\\
s_i&=\sum_{\ell=1}^{K}Q^{\mathrm{row}}_{i\ell},
 &\mathcal C_1(Q)_{ik}&=Q^{\mathrm{row}}_{ik}/s_i.
\end{aligned}
\label{eq:supp_capacity_reweighting}
\end{equation}

\subsection{Training Schedules}
TSA-MVC is trained for $T=200$ epochs.
At epoch
$t\in\{1,\ldots,T\}$, the training objective is
\begin{equation}
\mathcal{L}_{\mathrm{train}}
=
\lambda_{\mathrm{con}}\mathcal{L}_{\mathrm{con}}
+
\lambda_{\mathrm{col}}\mathcal{L}_{\mathrm{col}}
+
\lambda_{\mathrm{bal}}\mathcal{L}_{\mathrm{bal}},
\label{eq:supp_objective_schedule}
\end{equation}
where
\begin{equation}
\lambda_{\mathrm{con}}
=
\gamma^{t/T_{\mathrm{decay}}},
\qquad
\lambda_{\mathrm{col}}
=
\begin{cases}
0, & t<T_{\mathrm{start}},\\
1, & t\geq T_{\mathrm{start}}.
\end{cases}
\label{eq:supp_loss_coefficients}
\end{equation}
We set $\gamma=0.5$, $T_{\mathrm{decay}}=30$, and
$T_{\mathrm{start}}=21$, yielding a 20-epoch warm-up before
$\mathcal{L}_{\mathrm{col}}$ is activated. The dataset-specific values of
$\lambda_{\mathrm{bal}}$ are listed in
Table~\ref{tab:experimental_configs}.

\subsection{Topology Graph Maintenance Schedule}

Let $\mathcal{T}_{\mathrm{ref}}$ and $\mathcal{T}_{\mathrm{reset}}$ denote
the epochs for graph refinement and partial reset, respectively, and let
$T_{\mathrm{final}}$ denote the last epoch of topology graph maintenance.
Let $\eta$ and $\lambda_r$ denote the mixing coefficients for graph refinement
and partial reset, respectively. For the 200-epoch training schedule, we set
$\eta=0.99$, $\lambda_r=0.8$, $T_{\mathrm{final}}=150$,
$\mathcal{T}_{\mathrm{ref}}=\{55,60,\ldots,150\}$, and
$\mathcal{T}_{\mathrm{reset}}=\{20,40,\ldots,100\}$. When both operations are scheduled for the same epoch,
graph refinement is performed first, followed by partial reset. The topology
graph remains fixed for $t>T_{\mathrm{final}}$.

\section{Experimental Details}

\paragraph{Datasets and configurations.}
Table~\ref{tab:experimental_configs} summarizes the statistics of the six
evaluation datasets and their corresponding TSA-MVC configurations.

\begin{table*}[t]
\centering
\begingroup
\fontsize{8.1pt}{8.5pt}\selectfont
\renewcommand{\arraystretch}{1.1}

\begin{tabular*}{\textwidth}{
@{\extracolsep{\fill}}
lcccccccccccc
@{}
}
\toprule
\multirow{2}{*}{Dataset}
& \multicolumn{4}{c}{Dataset Statistics}
& \multicolumn{8}{c}{Configuration} \\
\cmidrule(lr){2-5}
\cmidrule(lr){6-13}
& $N$ & $K$ & $V$ & Dimensions
& $d$ & Encoder widths & $B$ & $k_g$
& $\tau_c$ & $\tau_2$ & $\alpha$ & $\lambda_{\mathrm{bal}}$ \\
\midrule
Handwritten
& 2000 & 10 & 6 & [240, 76, 216, 47, 64, 6]
& 64 & [512, 256] & 2000 & 15 & 0.50 & 0.10 & 0.50 & 0.10 \\

UCI-Digit
& 2000 & 10 & 3 & [64, 76, 216]
& 64 & [256, 128] & 2000 & 20 & 0.50 & 0.10 & 0.50 & 0.10 \\

Wiki\_fea
& 2866 & 10 & 2 & [128, 10]
& 32 & [256, 128] & 2000 & 15 & 0.20 & 0.35 & 0.50 & 0.05 \\

Caltech101-20
& 2386 & 20 & 6 & [48, 40, 254, 1984, 512, 928]
& 64 & [1024, 512] & 2000 & 19 & 0.65 & 0.50 & 0.40 & 0.03 \\

Prokaryotic
& 551 & 4 & 3 & [438, 3, 393]
& 32 & [512, 128] & 551 & 15 & 0.20 & 0.30 & 0.50 & 0.10 \\

COIL20
& 1440 & 20 & 3 & [1024, 3304, 6750]
& 80 & [1024, 512] & 1440 & 20 & 0.70 & 0.10 & 0.40 & 0.10 \\
\bottomrule
\end{tabular*}
\endgroup
\caption{Dataset statistics and configurations.
Shared settings include $\epsilon=0.05$,
$\tau_f=\tau_1=0.1$, and $\tau_{\mathrm{sharp}}=0.5$.}
\label{tab:experimental_configs}
\end{table*}

\begin{table*}[ht]
\centering
\resizebox{\textwidth}{!}{
\begin{tabular}{lccccccccc}
\toprule
\multirow{2}{*}{Method}
& \multicolumn{3}{c}{Handwritten}
& \multicolumn{3}{c}{UCI-Digit}
& \multicolumn{3}{c}{Wiki\_fea} \\
\cmidrule(lr){2-4}\cmidrule(lr){5-7}\cmidrule(lr){8-10}
& ACC & NMI & ARI & ACC & NMI & ARI & ACC & NMI & ARI \\
\midrule
SCMVC
& \underline{92.16$\pm$0.50} & 84.95$\pm$0.75 & \underline{83.37$\pm$1.00}
& \underline{91.62$\pm$0.35} & 84.20$\pm$0.52 & \underline{82.44$\pm$0.66}
& 55.32$\pm$0.76 & 48.52$\pm$0.82 & 39.36$\pm$0.97 \\
DeepMVC
& 85.46$\pm$5.05 & \underline{88.27$\pm$3.20} & 81.77$\pm$5.51
& 79.24$\pm$7.44 & 79.31$\pm$5.21 & 70.65$\pm$8.37
& \underline{55.91$\pm$3.65} & 51.53$\pm$2.26 & \underline{41.02$\pm$2.69} \\
CVCL
& 83.90$\pm$8.13 & 84.50$\pm$5.06 & 78.07$\pm$9.03
& 87.60$\pm$5.16 & 84.06$\pm$2.20 & 79.16$\pm$4.15
& 42.35$\pm$2.98 & 26.36$\pm$2.83 & 20.59$\pm$3.17 \\
MFLVC
& 82.62$\pm$3.52 & 81.76$\pm$2.17 & 74.53$\pm$3.46
& 86.56$\pm$4.20 & 82.81$\pm$2.83 & 78.14$\pm$4.76
& 54.70$\pm$2.41 & 49.42$\pm$2.00 & 39.45$\pm$2.45 \\
GCFAggMVC
& 81.09$\pm$2.40 & 80.43$\pm$1.35 & 72.30$\pm$1.96
& 88.91$\pm$3.92 & \underline{84.56$\pm$2.73} & 79.56$\pm$4.35
& 51.79$\pm$2.31 & 49.30$\pm$1.10 & 36.52$\pm$1.55 \\
SSLNMVC
& 79.78$\pm$4.11 & 78.27$\pm$3.84 & 70.29$\pm$4.92
& 88.75$\pm$4.69 & 84.33$\pm$3.64 & 80.51$\pm$5.92
& 49.61$\pm$3.35 & 46.23$\pm$2.41 & 34.07$\pm$2.76 \\
DealMVC
& 72.83$\pm$3.95 & 73.15$\pm$2.45 & 62.44$\pm$3.99
& 76.29$\pm$4.48 & 74.98$\pm$3.34 & 66.25$\pm$5.27
& 45.81$\pm$2.14 & 38.69$\pm$1.40 & 29.02$\pm$1.23 \\
MAGIC
& 77.91$\pm$3.97 & 71.30$\pm$1.87 & 64.04$\pm$2.59
& 84.28$\pm$4.80 & 76.28$\pm$2.18 & 71.92$\pm$4.10
& 53.78$\pm$2.96 & \underline{51.72$\pm$1.93} & 41.00$\pm$3.49 \\
\midrule
TSA-MVC
& \textbf{96.45$\pm$0.19} & \textbf{92.71$\pm$0.37} & \textbf{92.24$\pm$0.42}
& \textbf{92.89$\pm$0.64} & \textbf{86.62$\pm$0.81} & \textbf{85.10$\pm$1.22}
& \textbf{56.88$\pm$3.95} & \textbf{53.64$\pm$1.59} & \textbf{43.88$\pm$3.88} \\
\midrule
\multirow{2}{*}{Method}
& \multicolumn{3}{c}{Caltech101-20}
& \multicolumn{3}{c}{Prokaryotic}
& \multicolumn{3}{c}{COIL20} \\
\cmidrule(lr){2-4}\cmidrule(lr){5-7}\cmidrule(lr){8-10}
& ACC & NMI & ARI & ACC & NMI & ARI & ACC & NMI & ARI \\
\midrule
SCMVC
& 42.72$\pm$1.37 & 55.51$\pm$1.27 & 33.33$\pm$2.09
& 52.43$\pm$2.69 & 23.89$\pm$2.86 & 15.97$\pm$2.99
& \textbf{76.60$\pm$1.49} & \underline{83.57$\pm$1.29} & \underline{70.85$\pm$2.47} \\
DeepMVC
& 35.32$\pm$1.50 & 56.92$\pm$1.89 & 26.89$\pm$1.73
& 49.04$\pm$4.02 & 24.71$\pm$5.38 & 15.19$\pm$3.55
& 70.00$\pm$3.42 & 78.83$\pm$1.70 & 62.30$\pm$3.77 \\
CVCL
& 33.44$\pm$1.45 & 54.84$\pm$1.54 & 23.13$\pm$0.95
& 49.78$\pm$7.50 & 6.49$\pm$4.72 & 2.84$\pm$3.30
& 64.38$\pm$4.14 & 74.69$\pm$2.83 & 55.60$\pm$4.86 \\
MFLVC
& 40.35$\pm$2.24 & \underline{59.29$\pm$0.85} & 31.67$\pm$2.14
& 49.35$\pm$3.99 & 23.58$\pm$3.38 & 13.68$\pm$2.97
& 50.53$\pm$6.13 & 70.12$\pm$5.92 & 46.49$\pm$7.20 \\
GCFAggMVC
& 38.40$\pm$1.71 & 58.30$\pm$0.59 & 27.74$\pm$1.13
& 47.17$\pm$5.47 & 22.99$\pm$5.41 & 12.61$\pm$5.30
& \underline{76.51$\pm$3.16} & 82.97$\pm$1.79 & 70.18$\pm$3.96 \\
SSLNMVC
& 34.99$\pm$1.59 & 58.29$\pm$1.20 & 25.90$\pm$0.64
& 45.23$\pm$5.16 & 20.38$\pm$4.63 & 11.65$\pm$3.14
& 56.03$\pm$5.99 & 71.39$\pm$3.31 & 49.55$\pm$5.29 \\
DealMVC
& \underline{48.51$\pm$5.00} & 57.46$\pm$1.99 & \textbf{45.04$\pm$6.66}
& 51.60$\pm$2.92 & 20.65$\pm$5.04 & 15.32$\pm$3.29
& 46.23$\pm$11.12 & 63.18$\pm$11.67 & 39.37$\pm$12.62 \\
MAGIC
& 33.13$\pm$2.31 & 44.73$\pm$0.95 & 21.77$\pm$1.62
& \underline{55.70$\pm$0.57} & \underline{31.68$\pm$0.47} & \underline{19.77$\pm$0.56}
& 58.83$\pm$3.80 & 73.82$\pm$1.41 & 50.42$\pm$3.13 \\
\midrule
TSA-MVC
& \textbf{49.74$\pm$3.51} & \textbf{61.10$\pm$1.88} & \underline{40.35$\pm$4.57}
& \textbf{55.77$\pm$5.20} & \textbf{31.77$\pm$4.98} & \textbf{20.22$\pm$4.89}
& 75.74$\pm$3.05 & \textbf{84.67$\pm$1.14} & \textbf{71.89$\pm$2.64} \\
\bottomrule
\end{tabular}
}
\caption{Complete clustering results (\%) on six datasets. Best and second-best results are bold and underlined, respectively.}
\label{tab:main_results_detail}
\end{table*}

\paragraph{Experimental results.}
Table~\ref{tab:main_results_detail} additionally reports the standard deviations over ten runs.

\paragraph{Geometry metrics.}
After training, we center and normalize the learned class centers and
perturbed ETF reference vectors so that Compact, RefAlign, and RefGap
reflect relative angular geometry rather than global translation or scale.
Let $g_i$ denote the ground-truth label of the $i$-th sample, and let
$N_k$ denote the number of samples in the $k$-th class. First, we normalize
each final fused representation as
$\bar z_i=z_i/\|z_i\|_2$. We then compute the class mean $r_k$, the average of
class means $\bar r$, and the class center $\mu_k$ as
\begin{equation}
\begin{aligned}
r_k&=\frac{1}{N_k}\sum_{i:g_i=k}\bar z_i,\\
\bar r&=\frac{1}{K}\sum_{k=1}^{K}r_k,\\
\mu_k&=\frac{r_k-\bar r}{\|r_k-\bar r\|_2}.
\end{aligned}
\label{eq:supp_class_geometry}
\end{equation}

We then center and $\ell_2$-normalize the perturbed ETF reference vectors:
\begin{equation}
\bar m=\frac{1}{K}\sum_{j=1}^{K}m_j,
\qquad
\tilde m_j=\frac{m_j-\bar m}{\|m_j-\bar m\|_2}.
\label{eq:supp_reference_geometry}
\end{equation}

To obtain the matching between classes and perturbed ETF reference vectors,
we use the Hungarian algorithm to maximize the total alignment between class
centers and reference vectors:
\(\pi=\arg\max_{\pi\in\mathfrak S_K}
\sum_{k=1}^{K}\mu_k^\top\tilde m_{\pi(k)}\).
Here, $\pi(k)$ is the index of the reference vector matched to the $k$-th
class center.

To measure within-class concentration, we center and $\ell_2$-normalize each
sample as $\tilde z_i=(\bar z_i-\bar r)/\|\bar z_i-\bar r\|_2$ and compute
Compact as
\begin{equation}
\mathrm{Compact}
=\frac{1}{N}\sum_{i=1}^{N}\tilde z_i^\top\mu_{g_i}.
\label{eq:supp_compact}
\end{equation}

RefAlign measures the average alignment between each class center and its
matched perturbed ETF reference vector:
\begin{equation}
\mathrm{RefAlign}
=\frac{1}{K}\sum_{k=1}^{K}\mu_k^\top\tilde m_{\pi(k)}.
\label{eq:supp_refalign}
\end{equation}

RefGap measures the average discrepancy between the pairwise inner products
of the learned class centers and those of the matched reference vectors:
\begin{equation}
\mathrm{RefGap}
=\frac{1}{K(K-1)}\sum_{k\ne\ell}
\left|\mu_k^\top\mu_\ell-
\tilde m_{\pi(k)}^\top\tilde m_{\pi(\ell)}\right|.
\label{eq:supp_refgap}
\end{equation}
Higher Compact indicates greater within-class concentration, while higher RefAlign and lower RefGap indicate closer agreement with the perturbed ETF geometry.

\end{document}